\documentclass{article}
\usepackage{ijcai27}

\usepackage{times}
\usepackage{soul}
\usepackage{url}
\usepackage[hidelinks]{hyperref}
\usepackage[utf8]{inputenc}
\usepackage[small]{caption}
\usepackage{graphicx}
\usepackage{amsmath}
\usepackage{amsthm}
\usepackage{booktabs}
\usepackage{algorithm}
\usepackage{algorithmic}
\usepackage[switch]{lineno}
\usepackage{xspace}

\newtheorem{definition}{Definition}

\title{NL2KS: Generating Kripke Structures from Natural Language}

\author{
Andrea~Capone$^1$\and
Angelo~Ciaramella$^3$\and
Francesco~Noviello$^1$\and
Vadim~Malvone$^{2}$\And
Aniello~Murano$^1$\\
\affiliations
$^1$University of Naples Federico II\\
$^2$T\'el\'ecom Paris, Institut Polytechnique de Paris\\
$^3$University of Naples ``Parthenope''\\
\emails
\{andrea.capone, aniello.murano\}@unina.it,
francesco.noviello@studenti.unina.it,
vadim.malvone@telecom-paris.fr,
angelo.ciaramella@uniparthenope.it
}

\newcommand{\nlks}{\textsc{NL2KS}\xspace}

\begin{document}

\maketitle

\begin{abstract}
Model checking can verify a system only against a formal model of it, and besides state explosion a second obstacle comes earlier: writing that model from an informal description is still a manual, error-prone step. We study whether large language models (LLMs) can take over this step, and how to measure it exactly: a model checker cannot tell whether a model is the one a text describes, but bisimulation with a reference model can. We introduce \nlks, a benchmark of 3{,}000 explicit descriptions paired with Kripke structures from five domains, with 2 to 28 states and six difficulty levels, correct by construction and automatically checked against the text. LLMs answer in a canonical text that a deterministic parser turns into a Kripke structure, compared with the ground truth by bisimulation up to the renaming of propositions, with no human or LLM judge. On two domains unseen in training and with few-shot prompts, a 9B model fine-tuned with QLoRA reaches 92.4\% bisimilar answers, against 57.0\% before fine-tuning and 79.6\% for Gemini~3.5 Flash-Lite: it is significantly better than Gemini, not significantly different from a 31B model in most fine-tuning runs, and below the strongest model we evaluate, a 27B. The remaining errors concentrate on structures larger than any training example and on the most indirect descriptions.
\end{abstract}

\section{Introduction}
\label{sec:intro}

Formal methods give mathematical guarantees about the behaviour of a system, and model checking is
among their most successful instances. It verifies whether a system satisfies a property expressed in
a temporal logic, such as LTL or CTL, by exhaustively exploring a formal model of its behaviour,
typically a Kripke structure~\cite{Kripke1963} whose states are labelled with the atomic propositions
that hold in them~\cite{grumberg1999,baier2008principles}. When the property does not hold, the model
checker returns a counterexample, an execution that shows why, so the verdict is both certain and
explainable. Recognised by the 2007 Turing Award, model checking is routinely used to verify hardware
designs, communication protocols and safety-critical software, and the same formal reasoning supports
the specification and verification of intelligent and multi-agent
systems~\cite{calegari2021logicbasedmas}. As AI systems take decisions in settings where errors are
costly, formal verification is increasingly advocated as a way to make them
trustworthy~\cite{zhang2025trustworthy}.

Model checking faces two well-known obstacles. The first is state explosion, which has been addressed for
decades by symbolic representations, partial-order reduction and
abstraction~\cite{grumberg1999,baier2008principles}. The second comes earlier: the model must be
written. Systems are first described informally, in requirements, manuals or conversations, and
turning these descriptions into a formal model is a manual task that requires expertise and is prone
to omissions. The verdict of the model checker is only as reliable as the model, and a wrong model
makes any verification, however scalable, meaningless: the step that produces the formal model is
the weakest link of the chain. This paper addresses the second obstacle.

Large language models (LLMs) are natural candidates for this step, but they cannot be trusted to be
right. Even well-calibrated language models must produce plausible but false statements at a non-zero
rate~\cite{kalai2024calibrated}, and LLMs are unreliable judges of their own
outputs~\cite{stechly2025selfverification}. A growing body of work therefore pairs LLMs with formal
tools: in the LLM-Modulo view, the LLM proposes and a sound external tool
verifies~\cite{kambhampati2024llmmodulo}. LLMs plan poorly on their own~\cite{valmeekam2023planbench},
but work well as formalisers that translate a problem into the language of a symbolic
planner~\cite{huang2025planningformalizers}; likewise, they translate mathematics into statements that
a proof assistant can check~\cite{wu2022}, and propose strategies that a formal verifier
certifies~\cite{aruta2026neurosymbolic}. Generating behavioural models from text follows the same
principle, with one difference: the LLM writes the model and the model checker reasons on it, but the
model checker can only tell whether the model satisfies a property, not whether the model is the one
that the text describes. Measuring this requires a reference model and an exact notion of equivalence
between models. Bisimulation provides one: two bisimilar models have the same branching behaviour and
satisfy the same temporal properties~\cite{baier2008principles}, so whether the LLM wrote the intended
model can be decided exactly, without a human or LLM judge.

\paragraph{Related work.}
Formal models can be learnt from the executions of a system rather than from text, as in active
automata learning~\cite{angluin1987learning}, but this requires access to the running system. Before
LLMs, state-transition graphs were synthesised from use cases~\cite{some2003}, timed reactive models
from structured requirements~\cite{carvalho2016}, and Kripke structures with LTL properties from
formalised use-case models~\cite{zaman2020}, all from structured or controlled input. LLMs have since
been used to generate UML sequence diagrams~\cite{ferrari2024modelgeneration} and state machines from
requirements~\cite{ninomiya2024statetransition,abdulkarim2026statemachines}, with prompting, retrieval
and repair strategies to improve reliability~\cite{faria2026reliable}, and to produce PDDL planning
domains from text~\cite{silver2024pdd,gestrin2024nl2plan}. Closer to our setting, Ramani et
al.~\shortcite{ramani2025bridging} translate natural-language plans into Kripke structures in NuSMV
format, assessed only through the verdict of the model checker on the plan, and SpecMAS generates
NuSMV models from operating procedures and repairs them with counterexamples until the properties it
extracts from the text are satisfied~\cite{agrawal2025specmas}. A parallel line of work produces
specifications rather than models. Early approaches restricted the input to controlled natural
languages, which trade expressiveness for predictable interpretation~\cite{kuhn2014}, or extracted
specifications from requirements with NLP pipelines~\cite{ghosh2016,boschen2016bridging}; neural and
LLM-based methods translate free text into temporal logics, refining LTL formulas interactively with
the user~\cite{cosler2023nl2spec}, mapping instructions to LTL and its
variants~\cite{fuggitti2023nl2ltl,chen2023nl2tl}, grounding commands in unseen
environments~\cite{liu2023lang2ltl}, or translating strategic requirements into ATL and
ATL$^*$~\cite{aruta2026translating}, and a recent roadmap documents the breadth of this
line~\cite{ferrari2025formalrequirements}. A formula, however, states what a system should do, whereas
a behavioural model states what the system \emph{is}: its states, the transitions between them and the
properties that hold in each state. How generated models are evaluated is the main gap. In the works
above, evaluation is mostly syntactic, structural, manual or indirect. Datasets exist for extracting
semantic information from technical specifications~\cite{ghosh2022specnfs}, domain models from
requirements~\cite{bozyigit2024domainmodels}, SysML system models, as in
SysMBench~\cite{jin2025sysmbench}, and protocol state machines from RFCs~\cite{shen2025psmbench}, and
they compare generated and reference models in different ways: MiniSpecBench, released with SpecMAS,
and SysMBench use an LLM judge; TLA+-Bench runs the model checker on the properties of the reference
specification, which does not imply that the generated one has the same
behaviour~\cite{bisharat2026tlabench}; LLM-generated game models have been compared with references by
a structural score up to a fixed depth, leaving bisimulation to future work~\cite{djaffal2026worldmodels}.
Closest to our protocol, Planetarium checks generated PDDL problems for equivalence with the reference
ones~\cite{zuo2025planetarium}, but a planning problem fixes an initial and a goal state rather than the
behaviour of a system. We are not aware of a benchmark that pairs natural-language descriptions with
Kripke structures and evaluates the generated models up to bisimulation.

\paragraph{Contribution.}
We introduce \nlks, a benchmark and an evaluation protocol for generating Kripke structures from
natural language. A model reads a description, writes a short analysis that links the words of the
text to model elements, and then writes the model in a canonical text that a deterministic parser turns
into a Kripke structure. We score the result by bisimulation up to the renaming of atomic propositions,
which identifies structures with the same branching behaviour: every state of one satisfies the same
CTL$^*$ formulas, up to that renaming, as some state of the other~\cite{baier2008principles}, and we
complement it with the number of wrong states, transitions and labels per answer. The dataset contains
3{,}000 descriptions paired with Kripke structures from five domains, with 2 to 28 states, four text
styles and six difficulty levels. It follows a model-first methodology: each Kripke structure is
sampled first and then described in natural language, so the ground truth is correct by construction,
and three automatic checks confirm that each description and its reference answer encode the sampled
model. The descriptions are meant as the input of this formalisation step, once the ambiguities of the
original text have been resolved. Using this protocol, we evaluate six models, from open models with 9B
to 32B parameters to a commercial API model, in zero- and few-shot settings, together with a 9B model
fine-tuned with QLoRA under two system prompts and three seeds (six runs). The test set contains two
domains never seen in training, and one of them includes structures larger than any training example.
With few-shot prompts, the fine-tuned 9B model reaches 92.4\% bisimilar answers on average over three
seeds, significantly better than Gemini~3.5 Flash-Lite in every run and not significantly different
from a 31B model in most runs, while the strongest model we evaluate, with 27B parameters, remains
significantly better in five of the six runs; after fine-tuning, a two-sentence prompt works as well as
a 200-line one. The remaining errors concentrate on structures larger than any training example and on
the most indirect descriptions.

The rest of the paper is organised as follows. Section~\ref{sec:prelim} recalls Kripke structures and
bisimulation and defines the task. Section~\ref{sec:dataset} describes the \nlks dataset and how it is
built. Section~\ref{sec:method} presents the canonical format and the parser, the evaluation protocol,
the prompts and the fine-tuning setup. Section~\ref{sec:experiments} reports the experimental
evaluation, with an analysis of where and how models fail. Section~\ref{sec:conclusion} discusses
limitations and future directions.

\section{Preliminaries}
\label{sec:prelim}

This section recalls the notions used throughout the paper. Kripke structures are the formal models that our task asks to generate; bisimulation is the equivalence we use to decide whether a generated structure describes the same behaviour as the intended one. Since the names of atomic propositions are
chosen freely when translating from text, we also consider bisimulation up to the renaming of propositions, which is our correctness criterion.

\begin{definition}[Kripke structure]
Let $AP$ be a finite set of atomic propositions. A Kripke structure over $AP$ is a tuple $M=\langle S,I,R,L\rangle$,
where $S$ is a finite set of states, $I\subseteq S$ is the set of initial states, $R\subseteq S\times S$
is a left-total transition relation, i.e.\ every state has at least one successor, and $L:S\to 2^{AP}$
labels each state with the propositions that hold in it~\cite{grumberg1999,baier2008principles}.
\end{definition}

Comparing a generated structure with the intended one by graph isomorphism would be too strict: a
structure that splits a state into two copies with the same labels and successors, e.g.\ two identical generated states where the intended structure has one, describes the same behaviour, but has one state more and
is not isomorphic to the intended one. Comparing their sets of
paths, as trace equivalence does, would be too weak, since it preserves linear-time but not
branching-time properties~\cite{baier2008principles}. We therefore compare structures by
bisimulation~\cite{park1981concurrency}, which preserves both linear-time and branching-time
properties, as recalled below.

\begin{definition}[Bisimulation]
Let $M_1$ and $M_2$ be Kripke structures over the same $AP$. A relation $Z\subseteq S_1\times S_2$ is a
bisimulation if, for every $(s_1,s_2)\in Z$: (i) $L_1(s_1)=L_2(s_2)$; (ii) for every $(s_1,s_1')\in R_1$
there is $(s_2,s_2')\in R_2$ with $(s_1',s_2')\in Z$; (iii) for every $(s_2,s_2')\in R_2$ there is
$(s_1,s_1')\in R_1$ with $(s_1',s_2')\in Z$.
\end{definition}

In finite structures, two states are bisimilar if and only if they satisfy the same CTL$^*$ formulas~\cite{baier2008principles}, so bisimulation
identifies exactly the states that no temporal property can tell apart. We say that $M_1$ and $M_2$
are bisimilar, written $M_1\sim M_2$, if there is a bisimulation that relates every state of $M_1$ to some
state of $M_2$ and vice versa; it can be computed by partition refinement~\cite{paige1987three} on the
disjoint union of the two structures. This notion does not single out initial states: a structure that differs from the intended one only in its initial state counts as correct. We accept this because every structure in our dataset has a single initial state and is strongly connected (Section~\ref{sec:dataset}), so the initial state only determines where executions start, while every state and transition remains reachable; moreover, the initial states can be set directly in the verification tool, where choosing them is a decision of the engineer. Bisimulation requires the two structures to use the same proposition names. A generated structure may
however use a different name for the same proposition, e.g.\ \texttt{ro-l} for \texttt{RoL}, without
changing its behaviour.

\begin{definition}[Bisimulation up to renaming]
$M_1$ and $M_2$ are bisimilar up to renaming, written $M_1\sim_\pi M_2$, if there is a bijection $\pi$
between the propositions that hold in at least one state of $M_1$ and those that hold in at least one state of $M_2$ such that $\pi(M_1)\sim M_2$, where $\pi(M_1)$ is
$M_1$ with every label $L_1(s)$ replaced by $\pi(L_1(s))$.
\end{definition}

\paragraph{Task.}
Given a natural-language description $x$ of an agent that moves between states, the task is to produce a
Kripke structure $\hat M$. The answer is correct if $\hat M\sim_\pi M$, where $M$ is the Kripke structure
described by $x$.

\section{Dataset}
\label{sec:dataset}

\nlks pairs natural-language descriptions with Kripke structures. It is built \emph{model-first}:
each structure is sampled from a domain schema and then described, so the ground truth is exact.

\paragraph{Explicit descriptions.}
Every description is explicit: each state, transition and true property is stated, possibly in
indirect words, and nothing is left to guess, as the formalisation step requires. A text written freely by an
engineer is often incomplete or ambiguous, and no reference structure exists for it until a
clarification step resolves the ambiguities: a conversational LLM asks the engineer about what is
missing or ambiguous and writes the result in the most direct of our styles; we provide a prompt for this step (see Data Availability). The texts are nevertheless varied: they contain 33{,}208 distinct sentences, 98\% of the test
sentences never occur in a training description, and 66\% of the distinct words of the test
descriptions never occur in training.

\paragraph{Domain schemas.}
Each of the five domains is defined by a schema that lists the plausible states of an agent, with a
short description of its activity in each state, the atomic propositions with the states where they
hold, and the plausible transitions, each with natural-language conditions. The domains are a coffee
machine, an elevator, a washing machine, the monitoring system of the RITE GNSS station at Campi
Flegrei, which recorded the largest ground uplift of its network~\cite{demartino2021ground}, and a
rocket carrying cargo between London and Paris, adapted from the 12-state model of van der Hoek et
al.~\shortcite{vanderhoek2005logic}; their schemas have 9 to 28 states and 6 to 18 propositions.

\paragraph{Sampling models.}
Every model starts from the single initial state of the schema. For a target size $n$, a
random spanning tree grown from it along plausible transitions makes $n$ states reachable; then the
mandatory transitions of the schema are added and, each with probability $0.5$, the other plausible
transitions and the allowed self-loops, and a state left without successors receives one, so that $R$
is left-total. Every model is strongly connected, since the initial state is reachable from every
state, and \emph{minimal}: no two states are bisimilar. No model repeats, and near-duplicates (same states, one transition apart) are avoided when possible.

\paragraph{Verbalisation.}
An explicit description can still be worded indirectly, and four styles measure robustness to this. \emph{Jam}, named after the rocket example from which the benchmark started, is close
to the canonical format: one fact per sentence, capitalised state names and named properties
(``satisfies the property of \texttt{technician-on-site}''). \emph{Plain} writes one fact per line,
with the deictic ``in this state'' and transitions that name only the target. \emph{Varied} uses a
synonym of ``state'' (phase, mode, stage, \dots) and a mix of pronouns and noun phrases.
\emph{Tricky} changes the synonym from sentence to sentence and adds inverted transitions (``the
satellite-search configuration follows the startup status''), deictic references (``here'',
``from there''), properties stated as qualities (``the antenna is receiving signals''), explicit
negations and ruled-out self-loops. Figure~\ref{fig:example} shows an example.

\begin{figure}[t]
\centering
\footnotesize
\fbox{\begin{minipage}{0.96\columnwidth}
\raggedright
\textbf{Input (tricky).} [\dots] The satellite-search configuration follows the startup status as
soon as the receiver has booted. [\dots] During the tracking stage, it tracks the visible satellites and records the raw
observations. In this stage, the antenna is receiving signals. [\dots]\\[2pt]
\textbf{Analysis (excerpt).}
\texttt{"The satellite-search configuration follows the startup status" $\to$ transition: startup to
satellite-search}\\[2pt]
\textbf{Canonical output (excerpt).}
\texttt{When the receiver has booted, the RITE monitoring system moves from the startup state to the
satellite-search state. [\dots] In the tracking state, the RITE monitoring system satisfies the
property of antenna-receiving-signals.}
\end{minipage}}
\caption{An abridged \nlks example from the GNSS domain (test set).}
\label{fig:example}
\vspace{8pt}
\small
\setlength{\tabcolsep}{4pt}
\begin{tabular}{llcccc}
\toprule
Domain & Split & States & Transitions & Labels & Words \\
\midrule
Coffee machine  & test  & 2--9  & 12.4 & 10.1 & 270 \\
GNSS station    & test  & 3--28 & 38.1 & 25.9 & 890 \\
Elevator        & train & 2--18 & 24.0 & 23.5 & 530 \\
Rocket cargo    & train & 2--12 & 15.1 & 18.9 & 464 \\
Washing machine & train & 4--20 & 23.4 & 37.0 & 612 \\
\bottomrule
\end{tabular}
\captionof{table}{The five domains of \nlks (600 pairs each).}
\label{tab:dataset}
\end{figure}

\paragraph{Reference answers and verification.}
For every description, the reference answer is written deterministically: an \texttt{<analysis>}
block that quotes, for every model element, the words that justify it, followed by the canonical text
(Section~\ref{sec:method}). Three automatic checks verify that both state exactly the sampled model: (i) our parser, the same used for evaluation, turns the reference answer, with and
without its analysis, into the sampled model; (ii) every fragment quoted in the analysis occurs
verbatim in the description; (iii) an independent rule-based reader, which shares no code with the
verbaliser and applies fixed reading conventions (e.g.\ ``here'' refers to the last named state),
rebuilds the sampled model from the description and the domain schema alone. All 3{,}000 pairs pass
the three checks. We also compared these conventions with a human reading on 30 pairs, six per domain
and covering the four styles: all 811 analysis lines were judged to be supported by the quoted words,
and no element stated in a description was missing from its analysis.

\paragraph{Difficulty levels and split.}
For each domain, the sizes admitted by the schema are split into three bands of increasing size;
combining the band (1--3) with the level of the style (jam 1, plain 2, varied 3, tricky 4) gives a
difficulty level from 1 to 6. Each domain contributes 600 pairs, 100 per level, so jam and tricky
texts, the only styles that can form levels 1 and 6, are more frequent. We split by domain: elevator,
rocket and washing machine form the training set (1{,}800 pairs), coffee machine and GNSS the test set
(1{,}200 pairs). Training models have at most 20 states, while the GNSS domain contains 200 models with
21 to 28 states, which also tests generalisation in size. Table~\ref{tab:dataset} gives, per domain, the range of states, the mean numbers of transitions and true labels, and the mean words per description.

\section{Method}
\label{sec:method}

Our approach separates what is learnt from what must be exact. A language model reads a description
$x$ and writes an answer $y$ in a controlled format; a deterministic parser $P$ maps $y$ to a structure
$P(y)$, which is compared with the ground truth $M$ by bisimulation up to renaming
(Section~\ref{sec:prelim}). The model defines a distribution $p_\theta(y \mid x)$ over answers, and
$\theta$ is the only learnt component: the meaning of an answer is fixed by $P$ and its correctness by
$\sim_\pi$, with no human or LLM judge.

\paragraph{Canonical format and parser.}
An answer ends with a \emph{canonical text}, a controlled language with one fact per sentence. With
$a$ the agent, $s$ and $t$ state names, $p$ a proposition and $c$ a condition, its sentences follow five
templates:
\begin{itemize}
\setlength{\itemsep}{0pt}
\item initial state: ``The $a$ is in a/an $s$ state.''
\item description: ``In the $s$ state, the $a$ \dots''
\item label: ``In the $s$ state, the $a$ satisfies the property of $p$.'' (a negated form, ``does not
satisfy'', is allowed and leaves $L$ unchanged)
\item transition: ``When $c$, the $a$ moves from the $s$ state to the $t$ state.''
\item self-loop: ``When $c$, the $a$ remains in the $s$ state.''
\end{itemize}
Every sentence names its states explicitly: the pronouns, deictics and synonyms of ``state'' that make
the input hard to read are not allowed in the output. The parser is a deterministic, pattern-based
reader. After removing the analysis block, it collects as states the names that precede the word
``state'', as transitions the pairs in transition and self-loop sentences, and as true labels the
pairs in label sentences; descriptions, which are not part of the structure, and any sentence outside
the templates are ignored. Hence the same answer always yields the same structure. Proposition names
are chosen by the model, which is why correctness is checked up to renaming. The parser does not read
the initial state, consistently with Section~\ref{sec:prelim}, and does not enforce left-totality: a
generated state without successors cannot be bisimilar to any state of a gold structure, so such an
answer is simply wrong.

\paragraph{The analysis block.}
Before the canonical text, the answer contains an \texttt{<analysis>} block with one line per decision, such as
the agent, the states and each description, transition, label or excluded self-loop, each preceded by
the words of the description that justify it (Figure~\ref{fig:example}). The block is an
intermediate step grounded in the input: instead of reasoning freely, the model must point to the
evidence for every element it writes, which also makes its errors inspectable. The parser discards
the block, so the analysis is never scored: an answer is judged only by the structure that its
canonical text denotes.

\paragraph{Evaluation protocol.}
An answer $y$ to a description of $M$ is \emph{correct} if $P(y) \sim_\pi M$, and \emph{strictly
correct} if $P(y) \sim M$, i.e.\ with $\pi$ the identity. We report accuracy, the percentage of
correct answers; an answer from which no structure can be read counts as wrong. The renaming $\pi$ is
searched by refining jointly a partition of the states and one of the propositions of the disjoint
union of the two structures, with backtracking when several candidates remain; the search is bounded
by $10^4$ steps, a bound never reached in our experiments.

Accuracy is all-or-nothing, so we complement it with the number of errors of an answer. Let $E(M)$ be
the set of elements of $M$: its states, its transitions and its true labels $(s,p)$ with $p \in L(s)$.
A matching $\sigma$ consists of two partial injections, from the states and from the propositions of
$\hat M = P(y)$ to those of $M$; elements left unmatched keep a name that does not occur in $M$. The
number of errors is
\[
n_{\mathit{err}}(y) = \bigl|\, \sigma(E(\hat M)) \,\triangle\, E(M) \,\bigr|,
\]
the number of states, transitions and labels that are missing or in excess. We build $\sigma$ greedily:
states and propositions with the same name are matched first; the remaining states are then matched
best-first by the labels, successors, predecessors and self-loops they share, and the remaining
propositions by the matched states in which they hold. Since every matching yields a valid count,
$n_{\mathit{err}}$ is an upper bound on the minimum over all matchings. A correct answer counts
$0$ errors, even when it is not isomorphic to $M$, and an unreadable answer counts $|E(M)|$. Finally,
an answer is \emph{truncated} if it reaches the token budget. To compare two systems on the same
descriptions we use the exact McNemar test~\cite{mcnemar1947}, recommended for comparing two classifiers
on a single test set~\cite{dietterich1998approximate}: if $b$ and $c$ descriptions are
answered correctly only by the first and only by the second system, then
$p = \min\bigl(1,\; 2 \sum_{k \le \min(b,c)} \binom{b+c}{k}\, 2^{-(b+c)}\bigr)$.

\paragraph{Prompting and decoding.}
A request consists of a system prompt and a user message. The \emph{full} system prompt (208 lines)
specifies the canonical format, the analysis block and how to resolve the constructions of
Section~\ref{sec:dataset}; it was written together with the reference answers while validating the
dataset, and was not changed after observing model outputs. The \emph{minimal} system prompt has two
sentences: rewrite the description in the canonical format, writing first the analysis and then the
canonical text. The user message contains the description, preceded in the few-shot setting by nine
worked examples. The examples were written by hand outside the five domains (e.g.\ a student, a
traffic light, a web server; one input is in Italian), and neither they nor the prompt mention a test
domain. Base models use only the full prompt: without training, the minimal prompt does not define the
format, and its role is to test whether fine-tuning makes the written rules unnecessary. Each
fine-tuned model uses the prompt it was trained with. We
do not constrain decoding to the format~\cite{willard2023outlines}: the parser tolerates text outside
the templates, and format restrictions can degrade reasoning~\cite{tam2024speakfreely}. Open models are
served with vLLM~\cite{kwon2023vllm} in bfloat16 and decoded greedily, with their reasoning mode
disabled; gpt-oss, whose reasoning cannot be disabled, runs at low reasoning effort and is scored on
its final answer. The token budget for an answer is twice the longest reference answer in the dataset
plus 64 tokens, with 8{,}192 extra tokens for gpt-oss.

\paragraph{Fine-tuning.}
We fine-tune Qwen3.5-9B~\cite{qwen35} on the 1{,}800 training pairs, none of which exceeds the maximum
length of 32{,}768 tokens, once with each system prompt. Each pair $(x,y)$ is rendered as a zero-shot
request with the same chat template used at evaluation, and the loss is the negative log-likelihood of
the reference answer alone, analysis included, with the prompt tokens masked:
\[
\mathcal{L}(\theta) = -\sum_{(x,y) \in D} \sum_{t=1}^{|y|} \log p_\theta(y_t \mid x, y_{<t}).
\]
We use QLoRA~\cite{dettmers2023qlora}: the base weights are frozen and quantised to 4-bit NF4 with
double quantisation and bfloat16 computation, and LoRA adapters~\cite{hu2022lora} of rank 64
($\alpha = 128$, dropout $0.05$) are trained on the attention projections of the full-attention layers
and on the MLP projections of all layers of the language model; the vision encoder is left untouched.
Optimisation uses paged 8-bit AdamW with learning rate $10^{-4}$, cosine decay and 10\% warm-up,
weight decay $0.01$, gradient clipping at $0.3$, an effective batch of 32 and 3 epochs. Adapters, optimiser and schedule follow the 4-bit configuration that Aruta
et al.~\shortcite{aruta2026translating} use for a 7B model on a related translation task, except for
the maximum length, which fits our longer examples, and the number of epochs (3 instead of 8). There is
no checkpoint selection, and we evaluate the adapter obtained at the end of training. Each configuration is trained
with three seeds; a run takes about 4 hours with the minimal prompt and 8 with the full one on a single
H100 GPU.

\section{Experiments}
\label{sec:experiments}

\begin{table}[b]
\centering
\footnotesize
\setlength{\tabcolsep}{2pt}
\resizebox{\columnwidth}{!}{%
\begin{tabular}{lcccccc}
\toprule
 & ZS & \multicolumn{4}{c}{FS} \\
\cmidrule(lr){2-2}\cmidrule(lr){3-6}
Model & Acc. & Acc. & Err. & Med. & Trunc. \\
\midrule
Qwen3.5-9B (base) & 44.7 & 57.0 & 1.97 & 2.0 & 0.7 \\
gpt-oss-20b & 3.9 & 16.2 & 30.97 & 24.0 & 2.1 \\
Qwen3.8-27B & \textbf{94.8} & \textbf{95.8} & \textbf{0.11} & \textbf{1.0} & 0.0 \\
Gemma 4 31B & 91.9 & 93.6 & 0.14 & 2.0 & 0.0 \\
Qwen2.5-Coder-32B & 42.3 & 61.2 & 8.84 & 6.0 & 0.2 \\
Gemini 3.5 F-Lite & 74.9 & 79.6 & 0.95 & 2.0 & 0.0 \\
\midrule
9B FT, minimal & 65.1{\tiny$\pm$16.5} & 91.5{\tiny$\pm$0.6} & 2.41{\tiny$\pm$0.25} & 1.7{\tiny$\pm$0.6} & 1.5{\tiny$\pm$0.2} \\
9B FT, full & 52.2{\tiny$\pm$24.6} & 92.4{\tiny$\pm$2.3} & 2.22{\tiny$\pm$1.48} & 17.8{\tiny$\pm$14.8} & 1.1{\tiny$\pm$0.8} \\
\bottomrule
\end{tabular}}
\caption{Results on the test set (1{,}200 pairs). FT: fine-tuned Qwen3.5-9B.}
\label{tab:results}
\end{table}

\begin{table}[t]
\centering
\scriptsize
\setlength{\tabcolsep}{3pt}
\begin{tabular}{lcccccc}
\toprule
 & \multicolumn{2}{c}{Gemini F-Lite} & \multicolumn{2}{c}{Gemma 4 31B} & \multicolumn{2}{c}{Qwen3.8-27B} \\
\cmidrule(lr){2-3}\cmidrule(lr){4-5}\cmidrule(lr){6-7}
Run & $b$\,/\,$c$ & $p$ & $b$\,/\,$c$ & $p$ & $b$\,/\,$c$ & $p$ \\
\midrule
FT min., seed 42 & 187\,/\,52 & $<10^{-4}$ & 59\,/\,92 & 0.009 & 32\,/\,91 & $<10^{-4}$ \\
FT min., seed 43 & 197\,/\,50 & $<10^{-4}$ & 59\,/\,80 & 0.089 & 37\,/\,84 & $<10^{-4}$ \\
FT min., seed 44 & 194\,/\,46 & $<10^{-4}$ & 59\,/\,79 & 0.105 & 35\,/\,81 & $<10^{-4}$ \\
FT full, seed 42 & 187\,/\,59 & $<10^{-4}$ & 53\,/\,93 & 0.001 & 30\,/\,96 & $<10^{-4}$ \\
FT full, seed 43 & 215\,/\,31 & $<10^{-4}$ & 66\,/\,50 & 0.163 & 41\,/\,51 & 0.348 \\
FT full, seed 44 & 190\,/\,39 & $<10^{-4}$ & 58\,/\,75 & 0.165 & 29\,/\,72 & $<10^{-4}$ \\
\bottomrule
\end{tabular}
\caption{Exact McNemar test in few-shot on the test set.}
\label{tab:significance}
\end{table}

\begin{table}[t]
\centering
\scriptsize
\setlength{\tabcolsep}{1.5pt}
\resizebox{\columnwidth}{!}{%
\begin{tabular}{lrcccccccc}
\toprule
Group & $n$ & \shortstack{Qwen3.5\\9B} & \shortstack{gpt-oss\\20b} & \shortstack{Qwen3.8\\27B} & \shortstack{Gemma 4\\31B} & \shortstack{Coder\\32B} & \shortstack{Gemini\\F-Lite} & \shortstack{FT\\min.} & \shortstack{FT\\full} \\
\midrule
\multicolumn{10}{l}{\emph{Number of states}} \\
2--5 & 345 & 63.5 & 31.3 & 97.7 & 93.9 & 87.5 & 83.2 & 98.0{\tiny$\pm$0.3} & 99.1{\tiny$\pm$0.3} \\
6--10 & 443 & 60.0 & 17.6 & 98.4 & 95.7 & 70.9 & 85.1 & 95.2{\tiny$\pm$1.4} & 97.7{\tiny$\pm$1.8} \\
11--15 & 111 & 63.1 & 1.8 & 96.4 & 93.7 & 54.1 & 83.8 & 95.8{\tiny$\pm$1.9} & 93.1{\tiny$\pm$6.6} \\
16--20 & 101 & 45.5 & 4.0 & 90.1 & 94.1 & 21.8 & 66.3 & 85.5{\tiny$\pm$4.6} & 82.2{\tiny$\pm$6.0} \\
21--28 & 200 & 41.5 & 1.0 & 89.0 & 88.0 & 18.5 & 65.5 & 73.0{\tiny$\pm$0.9} & 74.0{\tiny$\pm$4.3} \\
\midrule
\multicolumn{10}{l}{\emph{Style}} \\
jam & 367 & 69.5 & 26.7 & 98.4 & 100.0 & 91.0 & 96.5 & 99.9{\tiny$\pm$0.2} & 99.5{\tiny$\pm$0.4} \\
plain & 249 & 81.5 & 22.5 & 99.6 & 98.8 & 79.5 & 90.4 & 99.3{\tiny$\pm$0.6} & 99.6{\tiny$\pm$0.0} \\
varied & 246 & 39.0 & 9.3 & 93.9 & 90.2 & 45.1 & 66.7 & 97.2{\tiny$\pm$1.5} & 95.4{\tiny$\pm$0.8} \\
tricky & 338 & 38.5 & 5.0 & 91.4 & 85.2 & 27.2 & 62.7 & 72.6{\tiny$\pm$1.2} & 77.3{\tiny$\pm$8.2} \\
\midrule
\multicolumn{10}{l}{\emph{Test domains}} \\
coffee & 600 & 56.3 & 25.7 & 97.8 & 94.7 & 78.5 & 83.5 & 96.1{\tiny$\pm$1.2} & 98.8{\tiny$\pm$0.4} \\
GNSS & 600 & 57.7 & 6.7 & 93.7 & 92.5 & 44.0 & 75.7 & 87.0{\tiny$\pm$0.3} & 86.1{\tiny$\pm$4.3} \\
\midrule
\multicolumn{10}{l}{\emph{Training domains}} \\
elevator & 600 & 70.3 & 26.2 & 98.5 & 97.7 & 61.5 & 92.5 & -- & -- \\
rocket & 600 & 82.2 & 34.2 & 99.5 & 99.2 & 67.3 & 96.2 & -- & -- \\
washing m. & 600 & 64.2 & 20.8 & 98.0 & 98.2 & 52.7 & 83.2 & -- & -- \\
\bottomrule
\end{tabular}}
\caption{Few-shot accuracy (\%) by number of states and style on the test set, and by domain.}
\label{tab:breakdown}
\end{table}

\begin{table}[t]
\centering
\footnotesize
\setlength{\tabcolsep}{2pt}
\resizebox{\columnwidth}{!}{%
\begin{tabular}{lcccccc}
\toprule
Model & L1 & L2 & L3 & L4 & L5 & L6 \\
\midrule
Qwen3.5-9B (base) & 75.5 & 74.0 & 62.0 & 60.0 & 40.5 & 30.0 \\
gpt-oss-20b & 28.5 & 33.5 & 17.0 & 11.0 & 4.5 & 2.5 \\
Qwen3.8-27B & 100.0 & 99.0 & 96.5 & 96.5 & 91.0 & 91.5 \\
Gemma 4 31B & 100.0 & 100.0 & 94.5 & 94.0 & 88.5 & 84.5 \\
Qwen2.5-Coder-32B & 98.5 & 89.0 & 68.0 & 58.0 & 32.0 & 22.0 \\
Gemini 3.5 F-Lite & 95.5 & 93.0 & 87.0 & 76.5 & 66.0 & 59.5 \\
\midrule
9B FT, minimal & 100.0{\tiny$\pm$0.0} & 99.8{\tiny$\pm$0.3} & 100.0{\tiny$\pm$0.0} & 96.2{\tiny$\pm$0.6} & 87.0{\tiny$\pm$3.3} & 66.2{\tiny$\pm$1.8} \\
9B FT, full & 100.0{\tiny$\pm$0.0} & 99.8{\tiny$\pm$0.3} & 98.7{\tiny$\pm$0.8} & 95.2{\tiny$\pm$3.3} & 86.5{\tiny$\pm$3.5} & 74.5{\tiny$\pm$6.7} \\
\bottomrule
\end{tabular}}
\caption{Few-shot accuracy (\%) on the test set by difficulty level.}
\label{tab:levels}
\end{table}

\begin{table}[t]
\centering
\scriptsize
\setlength{\tabcolsep}{3pt}
\begin{tabular}{lcccccccc}
\toprule
Error & \shortstack{Qwen3.5\\9B} & \shortstack{gpt-oss\\20b} & \shortstack{Qwen3.8\\27B} & \shortstack{Gemma 4\\31B} & \shortstack{Coder\\32B} & \shortstack{Gemini\\F-Lite} & \shortstack{FT\\min.} & \shortstack{FT\\full} \\
\midrule
Wrong & 43.0 & 83.8 & 4.2 & 6.4 & 38.8 & 20.4 & 8.5 & 7.6 \\
\midrule
Empty & 3 & 56 & 2 & 0 & 0 & 0 & 18 & 14 \\
\#States & 1 & 5 & 8 & 1 & 31 & 1 & 2 & 0 \\
Tr.$+$ & 20 & 23 & 20 & 60 & 29 & 68 & 7 & 10 \\
Tr.$-$ & 49 & 27 & 35 & 35 & 45 & 24 & 14 & 9 \\
Loop$+$ & 9 & 9 & 0 & 4 & 12 & 9 & 5 & 1 \\
Loop$-$ & 7 & 6 & 0 & 0 & 7 & 1 & 1 & 1 \\
Lab.$+$ & 44 & 11 & 33 & 16 & 7 & 18 & 13 & 10 \\
Lab.$-$ & 23 & 20 & 22 & 8 & 31 & 19 & 58 & 66 \\
Trunc. & 2 & 2 & 0 & 0 & 0 & 0 & 18 & 14 \\
1 err. & 47 & 6 & 69 & 49 & 14 & 32 & 47 & 42 \\
\bottomrule
\end{tabular}
\caption{Error profiles in few-shot on the test set.}
\label{tab:errors}
\end{table}

\begin{figure}[t]
\centering
\footnotesize
\fbox{\begin{minipage}{0.96\columnwidth}
\raggedright
\textbf{Input (tricky).} [\dots] While in the ppp-solution configuration, it provides the absolute
position of RITE, tectonic trend included. [\dots] The PPP estimate is available only in ppp-solution,
rtk-solution and reference-unavailable. [\dots]\\[2pt]
\textbf{Analysis (excerpt).}
\texttt{"The PPP estimate is available only in ppp-solution, rtk-solution and reference-unavailable"
$\to$ property ppp-estimate-available in ppp-solution, rtk-solution, reference-unavailable; nothing is
written for the others}\\[2pt]
\textbf{Canonical output (excerpt).}
\texttt{In the ppp-solution state, the RITE monitoring system provides the absolute position of RITE,
tectonic trend included. [\dots]}
\end{minipage}}
\caption{A wrong answer of the fine-tuned model (full prompt, seed 42) on a GNSS description with 14
states.}
\label{fig:nolabel}
\end{figure}

\paragraph{Setup.}
We evaluate six models: three open models of 27 to 32B parameters, Qwen3.8-27B~\cite{qwen38}, Gemma~4
31B~\cite{gemma4} and the code-specialised Qwen2.5-Coder-32B~\cite{hui2024qwen25coder}; two smaller open
models, gpt-oss-20b~\cite{openai2025gptoss} and Qwen3.5-9B~\cite{qwen35}, the base of our fine-tuning;
and Gemini~3.5 Flash-Lite~\cite{gemini35}, a commercial model queried through its API with thinking
disabled and temperature 0. Open models run on H100 GPUs, one for the models up to 20B parameters and
two, with tensor parallelism, for the larger ones. Base models are evaluated on all 3{,}000 pairs and
fine-tuned models on the 1{,}200 test pairs, in zero- and few-shot settings. We report results on the
test set, whose two domains no fine-tuned model has seen; for fine-tuned models we give the mean and
standard deviation over the three seeds.

\paragraph{Main results.}
Table~\ref{tab:results} reports the accuracy (\%) in zero-shot (ZS) and, in few-shot (FS), also
the mean number of errors per answer, the median number of errors among wrong answers and the
percentage of truncated answers; the fine-tuned models (FT) are trained with the minimal or the full
system prompt. Two open models of about 30B parameters solve almost every
test description: Qwen3.8-27B reaches 95.8\% in few-shot and Gemma~4 31B 93.6\%. Base models never saw the generator, so
their zero-shot accuracy, up to 94.8\%, shows that the descriptions read as ordinary text, not as a
code to be learnt. Gemini~3.5 Flash-Lite
reaches 79.6\%, Qwen2.5-Coder-32B 61.2\% and the base Qwen3.5-9B 57.0\%; gpt-oss-20b solves 16.2\%,
and most of its wrong answers contain no readable state at all. Fine-tuning raises Qwen3.5-9B from
57.0\% to 92.4\% with the full prompt and 91.5\% with the minimal one, above Gemini and close to the
models three times its size. In few-shot, strict and structural accuracy differ by at most 1.1 points, so
answers that are wrong only in the names of propositions are rare. Worked examples help every base model, and
they are decisive after fine-tuning: in zero-shot the fine-tuned models are unstable across seeds
($65.1 \pm 16.5$ and $52.2 \pm 24.6$), and their wrong answers mostly add labels, using placeholders
such as \texttt{none} or state names as propositions.

\paragraph{Statistical significance.}
Table~\ref{tab:significance} compares each fine-tuned run in few-shot with the three strongest base
models by the exact McNemar test, where $b$ and $c$ are the descriptions solved only by the fine-tuned
run and only by the other model. Every run is significantly better than Gemini ($p < 10^{-4}$ in all
six runs). Against Gemma~4 31B the difference is not significant in four runs ($0.089 \le p \le
0.165$), while Gemma is significantly better in the other two ($p = 0.009$ and $p = 0.001$).
Qwen3.8-27B is significantly better than five of the six runs ($p < 10^{-4}$) and not significantly
different from the sixth ($p = 0.348$). Every run is also significantly better than the other three
base models ($p < 10^{-4}$).

\paragraph{Where models fail.}
Table~\ref{tab:breakdown} breaks the few-shot accuracy down by size, style and domain; its column $n$
gives the number of pairs in each group. For every model, accuracy
is lowest on the largest structures and on tricky texts. The fine-tuned model stays above 93\% up
to 15 states, falls to 82--86\% at 16 to 20 states and to 73--74\% beyond 20, a size never seen in
training, while Qwen3.8-27B and Gemma~4 31B stay at or above 88\%. On style, the fine-tuned model is
above 95\% on jam, plain and varied texts but reaches 73--77\% on tricky ones. By domain, GNSS is
harder than the coffee machine for every model except the base Qwen3.5-9B, and the fine-tuned model
drops from 96--99\% to 86--87\%. The test domains are harder in general, not only unseen in
fine-tuning: every base model except Qwen2.5-Coder-32B is less accurate on them, on average, than on the training
domains, on which none of them was trained (e.g.\ 79.6\% against 90.6\% for Gemini). The errors of the
fine-tuned model are concentrated in two ways. First, 1.5\% (minimal prompt) and 1.1\% (full prompt) of its answers are
truncated: the model enters a repetition loop inside the analysis block and reaches the token budget
without writing the canonical text; in 87 of the 93 cases, it repeats the synonyms of ``state''
found in the description. These answers are only
18\% and 14\% of the wrong ones, but they carry 66\% and 53\% of all errors; without them, the mean
number of errors drops from 2.41 to 0.83 and from 2.22 to 1.05. Second, many wrong answers are close to
the solution: 47\% and 42\% of them are a single element away from the correct structure, and missing labels are the most frequent error. The high median of the full prompt comes
from two seeds: in 56 and 23 of their wrong answers, all on tricky texts and almost all on GNSS, the
analysis lists the true labels but the canonical text contains no label sentence, so every label is
missing. Together with truncated answers, these make up about half of the wrong answers, and the median
falls among them; without them it is 1--2, as for the third seed and the minimal prompt. Figure~\ref{fig:nolabel} shows such an answer: the analysis
assigns every proposition, but none of the 21 true labels reaches the canonical text.

\paragraph{Difficulty levels.}
Table~\ref{tab:levels} reports accuracy by difficulty level (200 test pairs per level), which combines size band and style
(Section~\ref{sec:dataset}). Every model is less accurate at level 6 than at level 1, but the drop
separates the models: from 95.5\% to 59.5\% for Gemini and from 98.5\% to 22.0\% for
Qwen2.5-Coder-32B, against 100\% to 91.5\% for Qwen3.8-27B. The fine-tuned model is almost perfect up
to level 3 (at least 98.7\%), reaches 95--96\% at level 4 and 86--87\% at level 5, and falls to
66--75\% at level 6, which combines the largest size band with tricky texts.

\paragraph{Error profiles.}
Table~\ref{tab:errors} gives, for each model, the percentage of wrong answers (Wrong) and, among
them, the percentage that contain each kind of error, an answer possibly containing several: no
readable state (Empty), a wrong number of states, extra ($+$) or missing ($-$) transitions, self-loops
and true labels, truncation, and a single wrong element (1 err.); fine-tuned runs are pooled over the
three seeds. Models fail in different ways. Gemini and Gemma~4 31B mostly add
transitions that the description does not state (68\% and 60\% of their wrong answers), whereas the
fine-tuned model mostly omits labels (58\% and 66\%) and rarely adds transitions. Qwen2.5-Coder-32B
often produces more or fewer states than the description (31\%), and gpt-oss-20b often produces no
readable state at all (56\%). The empty answers of the fine-tuned model are its truncated ones (92 of
its 93 truncated answers are empty), and each of them counts every element of the gold structure as an
error. Qwen3.8-27B has few wrong
answers, and 69\% of them are a single element away from the correct structure.

\paragraph{Effect of the system prompt.}
After fine-tuning, the two-sentence prompt performs as well as the 208-line one in few-shot ($91.5 \pm
0.6$ against $92.4 \pm 2.3$, a difference within the variation across seeds) and varies less across
seeds. The rules of the canonical format are therefore learnt from the reference answers rather than
read from the prompt, which also halves the training time (Section~\ref{sec:method}).

\section{Conclusion}
\label{sec:conclusion}

Model checking gives guarantees only if the model is the right one, and writing it is still a manual task. We introduced \nlks, a benchmark for generating Kripke structures from natural language,
built model-first and evaluated exactly, by bisimulation up to the renaming of propositions, with no
human or LLM judge. With such a measure, how well LLMs perform this step becomes a matter of exact checks, and the answer is encouraging: on two unseen domains, open models of about 30B solve more than 93\% of the descriptions, and a 9B model fine-tuned in a few hours
on a single GPU reaches 92.4\%, significantly above a commercial model and not significantly
different from a 31B model in most runs. 

Our evaluation has a defined scope. The descriptions are explicit, as those produced by the
clarification step of Section~\ref{sec:dataset}; the prompt for that step is released but not
evaluated, and the whole pipeline remains to be measured on texts written by people. The consistency
between descriptions and structures rests on fixed reading conventions, compared with a human reading
on 30 pairs. Training structures have at most 20 states, and on larger ones accuracy drops to
73--74\%; generating them block by block, discussed below, remains to be evaluated. Finally, we
consider a single agent.

Future work follows from this scope. Descriptions written by people would test the whole pipeline,
from the clarification step to the generated structure. Larger structures could be generated block by block: the canonical format states
one fact per sentence and the parser collects them as sets, so the canonical texts produced for parts
of a description, split at state boundaries, can be concatenated, and shorter answers might also
reduce long repetition loops. Bisimulation and the number of errors can serve as verifiable rewards
for reinforcement learning, and abstaining when several sampled answers disagree would let a
verification pipeline reject uncertain models. Diagrams or speech could be turned into descriptions
and processed by the same pipeline. Finally, the approach extends to concurrent game
structures~\cite{alur2002alternating}, with alternating bisimulation~\cite{alur1998alternating} as
the criterion, so that tools such as VITAMIN~\cite{vitamin} could verify multi-agent systems
described in natural language. Within such a tool, the model could also act as a conversational
assistant that repairs a structure from user feedback or model-checking counterexamples.

\section*{Data Availability}
The dataset, the code, the adapters, the clarification prompt and all model answers are
available at \url{https://doi.org/10.6084/m9.figshare.35159560}.

\clearpage
\bibliographystyle{named}
\bibliography{ijcai27}
\end{document}